\documentclass{article} 
\usepackage{iclr2026_conference,times}

\usepackage{amsmath,amsfonts,bm}

\def\eqref#1{equation~\ref{#1}}

\def\1{\bm{1}}

\DeclareMathAlphabet{\mathsfit}{\encodingdefault}{\sfdefault}{m}{sl}
\SetMathAlphabet{\mathsfit}{bold}{\encodingdefault}{\sfdefault}{bx}{n}

\usepackage{hyperref}
\usepackage{url}
\usepackage{graphicx,booktabs,float}
\title{Learned Rotations for Low-Bandwidth
Pipeline-Parallel GRPO}

\author{
Paul Janson\\
\normalfont Concordia University\\
\normalfont Mila -- Quebec AI Institute\\
\normalfont Canada
\And
Eugene Belilovsky\\
\normalfont Concordia University\\
\normalfont Mila -- Quebec AI Institute\\
\normalfont Canada
}
\hypersetup{
    pdftitle={Learned Rotations for Low-Bandwidth Pipeline-Parallel GRPO},
    pdfauthor={Paul Janson, Eugene Belilovsky}
}
\iclrfinalcopy

\begin{document}

\maketitle
\lhead{Preprint}

\begin{abstract}
Communication-efficient model parallelism is essential
for enabling collaborative reinforcement learning (RL)
of large language models over low-bandwidth networks.
Unlike supervised training, online RL relies on the
policy to generate its own training data, making
aggressive communication compression particularly
challenging.
We investigate compression of activations and activation
gradients throughout pipeline-parallel group relative
policy optimization (GRPO).
While hybrid quantization preserves learning at moderate
compression ratios, more aggressive compression degrades
rollout quality and substantially reduces reward variation.
To overcome this limitation, we learn orthogonal coding
bases that concentrate activation energy into high-precision
coordinates and refine them to preserve next-token
predictions.
At $11.46\times$ payload compression, our learned basis
produces nine times as many informative reward groups
as the original basis before the first policy update.
In 300-step experiments on Qwen2.5-Math-1.5B with four
simulated pipeline stages, our approach achieves $62.4\%$
MATH-500 avg@8 accuracy, compared with $21.2\%$ using
the original basis and $63.0\%$ with uncompressed GRPO.
A packed systems test achieves a $2.81\times$
speedup in rollout generation and training forward and
backward passes under emulated 20 Mbit/s links.
\end{abstract}

\begin{figure}[H]
\centering
\includegraphics[width=\linewidth]{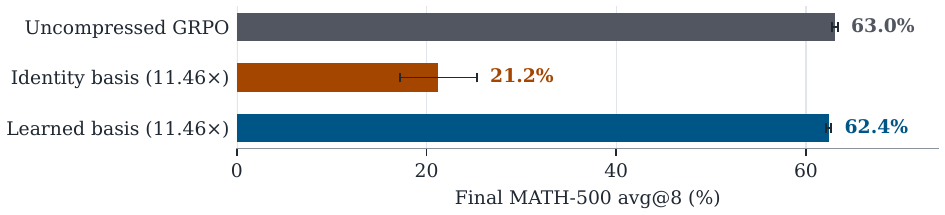}
\caption{\textbf{Learned coding bases recover GRPO at \(11.46\times\) payload compression.}
Final MATH-500 avg@8 after 300 steps on Qwen2.5-Math-1.5B with four
simulated stages. Scores use five seeds per run and evaluation with the
codec removed. Error bars denote sample standard deviations.}
\label{fig:teaser}
\end{figure}

\section{Introduction}
\label{sec:intro}
Reinforcement learning with verifiable rewards (RLVR) 
has emerged as an effective approach for improving 
the reasoning capabilities of large language models 
(LLMs)~\citep{lambert2024tulu,shao2024deepseekmath,guo2025deepseek,team2025kimi,yu2026dapo}.
Decentralized training offers an alternative to 
centralized GPU clusters by enabling collaboration 
among geographically distributed computational 
resources, including consumer GPUs~\citep{ryabinin2020towards,ryabinin2021moshpit,mcmahan2017communication,lian2017can,stich2018local}.
Recent advances in low-communication data parallelism 
have demonstrated the feasibility of coordinating 
training across distributed model replicas 
~\citep{douillard2023diloco,charles2025communicationefficient}.
However, as model sizes exceed the memory capacity 
of individual devices, distributing the model itself 
becomes necessary~\citep{dean2012large,shazeer2018mesh,shoeybi2019megatron,narayanan2021efficient,rajbhandari2020zero}.
Pipeline parallelism~\citep{huang2019gpipe,narayanan2019pipedream} provides a complementary approach 
by partitioning the model across devices, making it 
possible to train models that cannot fit on a single 
worker.

A central challenge of pipeline parallelism over geographically distributed devices is the communication of intermediate representations across bandwidth-constrained links~\citep{ryabinin_swarm_2023,ramasinghe2026subspace,janson2026learned,obeidi2026heterogeneous}. In reinforcement learning~\citep{barto2018reinforcement}, this communication occurs during both rollout generation and policy optimization. Autoregressive rollout generation requires transmitting intermediate activations at every decoding step, while policy optimization requires exchanging activations during the forward pass and activation gradients during the backward pass. Consequently, reducing communication throughout the entire reinforcement learning cycle is essential to making pipeline-parallel training practical over low-bandwidth networks.

Compressing pipeline communication during reinforcement
learning presents challenges that differ from those
encountered during pretraining.
While learned communication bottlenecks can be
incorporated into pretraining, allowing the model
to develop low ranked representations~\citep{pmlr-v306-janson26a,hu2021lora} compatible with compression
\citep{janson2026learned,ramasinghe2026subspace},
RL post-training starts from a pretrained model whose
representations already encode useful capabilities.
Moreover, unlike supervised training, where targets
are provided externally, reinforcement learning with
verifiable rewards relies on the policy to generate
its own training responses.
Aggressive activation compression can therefore
degrade the capabilities of the pretrained policy
and reduce the availability of informative learning
signals.
Effective communication compression must consequently
preserve enough of the pretrained policy's behavior
for reinforcement learning to remain effective.

In this work, we investigate communication compression
throughout pipeline-parallel group relative policy
optimization (GRPO)~\citep{shao2024deepseekmath}.
We first consider a hybrid compression scheme that
preserves the largest coordinates of each intermediate
representation at higher precision while quantizing
the remaining coordinates at lower precision.
We find that this approach preserves learning at
moderate compression ratios but fails to yield
substantial learning gains under tighter communication
budgets.
To overcome this limitation, we exploit the freedom
to change the basis~\citep{elhage2021mathematical,elhage2023privileged,liu2025spinquant,ashkboos2024quarot,ashkboos2024slicegpt} in which intermediate representations
are compressed without altering the underlying
uncompressed model.
We learn orthogonal coding bases that concentrate
activation energy into a small number of coordinates
and subsequently refine them to preserve the pretrained
policy's predictions.
This allows us to achieve more aggressive communication
compression while retaining the effectiveness of
reinforcement learning.
Experiments on Qwen2.5-Math-1.5B~\citep{yang2024qwen2} demonstrate that
the hybrid codec retains most of the final learning gains of uncompressed
GRPO at the tested payload reductions from $3.82\times$ to $6.86\times$
in the original basis.
At $11.46\times$ compression, learning the coding basis
improves final MATH-500 avg@8 accuracy from $21.2\%$
to $62.4\%$, compared with $63.0\%$ for uncompressed
GRPO (Figure~\ref{fig:teaser}).
We further show that the learned basis preserves
substantially more informative reward groups before
the first policy update, preserving more of the reward variation that
GRPO uses to assign relative advantages.
Finally, a packed systems implementation achieves a
$2.81\times$ wall-clock speedup for generation and training
forward and backward passes under emulated 20 Mbit/s links with
50 ms one-way latency.
These findings demonstrate the potential of aggressive
communication compression for enabling reinforcement
learning over bandwidth-constrained distributed infrastructure. We make the following contributions.

\begin{itemize}
    \item We develop a two-stage method for learning
    orthogonal coding bases that concentrate activation
    energy into high-precision coordinates and preserve
    next-token predictions at a fixed communication budget.

    \item We show that aggressive activation compression
    can reduce the availability of informative GRPO
    rollouts before the first policy update, and that
    learned coding bases substantially mitigate this
    effect.

    \item We demonstrate the practical runtime benefits
    of compressing both rollout and policy-update
    communication using a packed implementation under
    emulated low-bandwidth links.
\end{itemize}

\section{Related Work}
\label{sec:related}
\textbf{Decentralized training and pipeline communication.}
Recent work on decentralized training has primarily focused on reducing
replica synchronization through local optimization
\citep{douillard2023diloco,jaghouar2024intellect,douillard2025streaming,belilovsky2026inner,cagnasso2026spice,sarfi2025communication,therien2026muloco,charles2025communicationefficient},
with INTELLECT-2~\citep{team2025intellect} extending low-communication data parallelism to reinforcement learning.
Complementarily, SWARM~\citep{ryabinin_swarm_2023} and
Petals~\citep{borzunov2023petals} enable pipeline parallelism across
geographically distributed devices, while SDP~\citep{singh2025model}
avoids cross-worker activation exchange through end-to-end subnetworks.
Pipeline communication has been reduced through activation
quantization~\citep{wang2022fine}, lazy sample reuse~\citep{kong2025clapping},
structured sparsification~\citep{ramasinghe2025beyond,ramasinghe2026communication},
and subspace projections~\citep{ramasinghe2026subspace,obeidi2026heterogeneous,janson2026learned}.
These approaches leverage activation redundancy, predefined or learned
low-dimensional representations, and occasional uncompressed passes
for gradient correction. Our work instead focuses on reducing pipeline
communication during reinforcement learning, where GRPO generates
fresh completions from the compressed policy at each iteration.\\
\textbf{Quantization and rollout--training alignment.}
Following the computational invariance exploited by
SliceGPT~\citep{ashkboos2024slicegpt}, methods such as
QuaRot, DuQuant, SpinQuant, and FlatQuant
\citep{ashkboos2024quarot,lin2024duquant,
liu2025spinquant,sun2025flatquant}
use rotations or affine transformations to reduce
quantization error by suppressing activation outliers.
In contrast, our hybrid codec favors bases that
concentrate energy into the coordinates assigned
higher precision.
While ResQ~\citep{saxena2025resq} allocates precision
according to fixed PCA-derived subspaces, our codec
selects high-precision coordinates independently
for each token and learns boundary rotations to
preserve both activation energy and next-token
predictions.
In RL, truncated importance sampling, FP8-RL, and
QuRL~\citep{yao2025rollout,qiu2026fp8,li2026qurl}
address rollout--training mismatch through importance
weighting or adaptive clipping, while
QaRL~\citep{gu2026qarl} aligns training-side
computation with quantized rollouts.
Unlike these approaches, which primarily target
computational efficiency and rollout--training
mismatch, we target inter-stage communication,
compressing both activations and activation gradients
while retaining standard intra-stage computation.

\section{Compression-Aware Pipeline-Parallel GRPO}
\label{sec:cat}

\subsection{Problem Formulation}
\label{sec:problem}

We consider a language model policy $\pi_\theta$
partitioned into $P$ sequential pipeline stages,
with each stage residing on a separate worker.
During forward computation, each pipeline boundary
$\ell\in\{1,\ldots,P-1\}$ transmits an intermediate
activation $h_\ell\in\mathbb{R}^d$ per token, where
$d$ is the model's hidden dimension. During
backpropagation, the corresponding activation gradient
$g_\ell\in\mathbb{R}^d$ is transmitted in the reverse
direction. With \texttt{bfloat16} precision, each
vector requires $16d$ bits. We consider a
bandwidth-constrained setting in which each forward
and backward boundary message is subject to a payload
budget of $b<16d$ bits per token.

GRPO~\citep{shao2024deepseekmath} estimates the
learning signal by comparing the rewards of multiple
responses generated by the current policy.
For each prompt $x$, we sample a group of $G$
responses $y_1,\ldots,y_G$ and assign each response
a binary correctness reward $r_i=r(x,y_i)\in\{0,1\}$.
The advantage of response $i$ is computed relative
to the reward distribution within its group:
\begin{equation}
    A_i=\frac{r_i-\bar r}{s_r+\epsilon},
    \label{eq:grpo_advantage}
\end{equation}
where $\bar r$ and $s_r$ denote the group reward
mean and sample standard deviation, respectively,
and $\epsilon$ prevents division by zero.
For each batch, we take one token-normalized
policy-gradient update on nonempty responses with
nonzero advantages, without importance weights or
a reference-policy KL penalty. Responses are sampled
and scored using the same forward codec, and the
optimizer step is skipped when no responses remain
(Appendix~\ref{app:codec}).


Let $\mathcal{C}$ denote the collection of forward
and backward communication codecs applied at the
pipeline boundaries. Activation compression during
rollout generation induces a compressed policy
$\tilde{\pi}_{\theta,\mathcal{C}}$, while compression
of activation gradients affects subsequent policy
updates. Starting from a fixed pretrained checkpoint,
let $\theta_T(\mathcal{C})$ denote the model
parameters obtained after $T$ GRPO steps.
Our objective is to maximize the expected reward
of the resulting model under a fixed communication
budget:
\begin{equation}
    \begin{aligned}
        \max_{\mathcal{C}}\quad &
        J(\theta_T(\mathcal{C})) \\
        \text{subject to}\quad &
        b_\ell^f(\mathcal{C})\leq b,\quad
        b_\ell^b(\mathcal{C})\leq b,
        \quad \forall \ell.
    \end{aligned}
    \label{eq:communication_objective}
\end{equation}
Here, $b_\ell^f$ and $b_\ell^b$ denote the forward
and backward payloads per token at boundary $\ell$.
We define
$J(\theta)=
\mathbb{E}_{x\sim\mathcal{D}_{\mathrm{eval}},
\,y\sim\pi_\theta(\cdot|x)}[r(x,y)]$
using the uncompressed policy, thereby evaluating
the capabilities acquired during reinforcement
learning independently of compression-induced
distortion at inference time.

\subsection{Full-Pipeline Hybrid Compression}

\begin{figure}[!htbp]
    \centering
    \includegraphics[width=\linewidth]{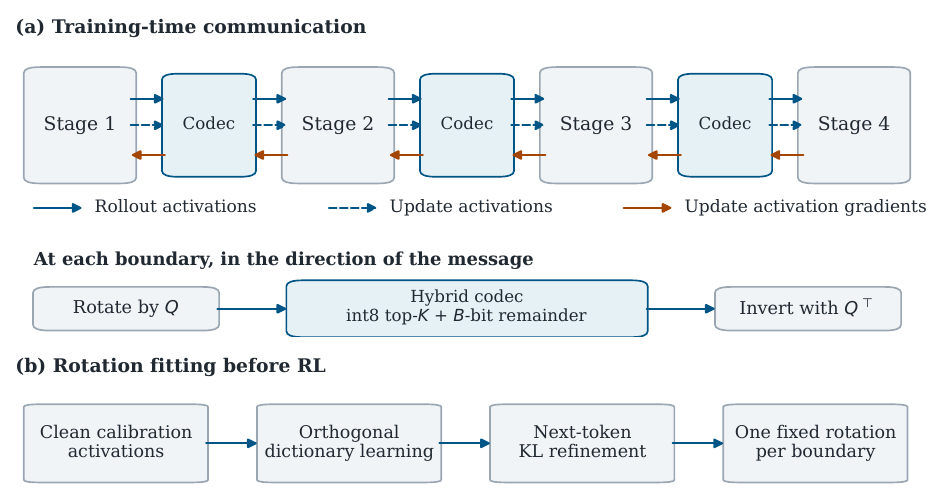}
    \caption{
    \textbf{Compression-aware pipeline-parallel GRPO
    with learned coding bases.}
    (a) Each boundary encodes rollout and update
    activations in the forward direction and
    activation gradients in the reverse direction.
    The sender rotates the vector before encoding,
    while the receiver decodes it and applies the
    inverse rotation.
    (b) Before RL, dictionary learning fits a basis
    to clean calibration activations, followed by
    next-token KL refinement to obtain one fixed
    rotation per boundary and choice of $K$.
    }
    \label{fig:overview}
\end{figure}

To address the communication-constrained objective,
we apply compression to all intermediate messages
exchanged between pipeline stages, including
activations during rollout generation and policy
optimization, as well as activation gradients during
backpropagation (Figure~\ref{fig:overview}).
Using the same activation codec during rollout
generation and policy optimization aligns their
forward computations up to numerical differences.
We refer to this approach as compression-aware
training (CAT), in which the model is optimized
under the communication constraints imposed by
the codecs.

A natural starting point for compressing intermediate
representations is top-$K$ sparsification, which
exploits the concentration of activation energy in
a small number of large-magnitude coordinates.
However, the remaining coordinates can collectively
contain information important to the pretrained
policy's predictions, making their complete removal
detrimental under aggressive compression.
We therefore adopt a hybrid compression scheme
that preserves the largest coordinates at higher
precision while quantizing the remainder at lower
precision.

Given a boundary vector $h\in\mathbb{R}^d$, we
identify the set $S$ of its $K$ largest-magnitude
coordinates and denote the remaining coordinates
by $R$. The selected coordinates are quantized to
\texttt{int8} using a shared absolute-maximum scale,
while the remaining coordinates are encoded using
a separate $B$-bit uniform quantizer with clipping.
The transmitted message consists of the high-precision
values and their indices, the low-precision remainder,
and two quantization scales.

Using $\lceil\log_2 d\rceil$ bits per index and
16 bits per scale, the resulting payload before
byte padding is
\begin{equation}
    b_{\mathrm{codec}}
    =K(8+\lceil\log_2 d\rceil)
    +B(d-K)+32.
    \label{eq:hybrid_payload}
\end{equation}
Relative to the original \texttt{bfloat16}
representation, this yields a payload compression
ratio of $16d/b_{\mathrm{codec}}$ before padding
and transport headers. For $d=1536$, $K=32$,
and $B=1$, the fields are byte-aligned and use
2,144 bits (268 bytes), corresponding to
$11.46\times$ payload compression.

We apply the same compression scheme to activation
gradients, computing the selected coordinates and
quantization scales independently for each gradient
vector. During backpropagation, we use an identity
straight-through estimator for the derivative of
the forward codec~\citep{bengio2013estimating,
yin2018understanding}. The backward codec then
compresses the resulting gradient message
independently.

\subsection{Limits of Aggressive Compression}

\begin{figure}[!htbp]
    \centering
    \includegraphics[width=\linewidth]{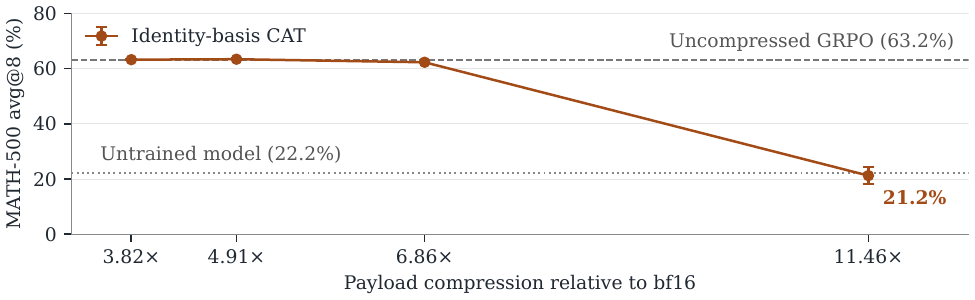}
    \caption{
    \textbf{Full-pipeline compression preserves
    learning at moderate payloads but loses its
    gain at $11.46\times$ in the original basis.}
    MATH-500 avg@8 accuracy after 300 GRPO steps
    using hybrid compression in the original
    activation basis. All models are evaluated
    without boundary compression. Error bars
    denote sample standard deviations across
    three seeds.
    }
    \label{fig:compression_limit}
\end{figure}

Having established a compression scheme for the
complete GRPO pipeline, we investigate how
aggressively communication can be reduced without
compromising learning.
Figure~\ref{fig:compression_limit} presents the
performance of hybrid compression in the original
activation basis across different communication
budgets. We perform 300 GRPO steps on
Qwen2.5-Math-1.5B with four simulated pipeline
stages and evaluate the resulting model without
boundary compression.

At compression ratios ranging from $3.82\times$
to $6.86\times$, the compressed training procedure
achieves performance comparable to uncompressed
GRPO, establishing the feasibility of substantial
communication reduction throughout reinforcement
learning. However, increasing the compression ratio
to $11.46\times$ by reducing the number of
high-precision coordinates from 112 to 32 decreases
final MATH-500 avg@8 accuracy from $62.3\%$ to
$21.2\%$, close to the base pretrained model's
accuracy of $22.2\%$.
One possible explanation for this failure is the
degradation of the policy generating the training
responses. With binary rewards, GRPO obtains nonzero
advantages only from groups containing both correct
and incorrect responses. As the probability of
generating a correct response decreases toward zero,
such informative groups become increasingly rare.
At $11.46\times$ compression in the original basis,
the pretrained model's sampled MATH-500 accuracy
drops from $20.2\%$ to $2.8\%$, suggesting that
severe activation distortion can substantially weaken
the learning signal before the model has an opportunity
to adapt. This motivates learning a coding basis
that better preserves the pretrained policy's behavior
under a fixed communication budget.
\subsection{Learned Coding Bases}
\label{sec:basis}

\paragraph{Orthogonal boundary transformations.}
Since the hybrid codec allocates precision according
to coordinate magnitudes, its effectiveness depends
on the activation basis. We introduce an orthogonal
transformation $Q\in\mathbb{R}^{d\times d}$, with
$Q^\top Q=I_d$, at each pipeline boundary.
The sender rotates the activation before compression,
and the receiver applies the inverse transformation:
\begin{equation}
    \hat h=C(hQ)Q^\top,
    \label{eq:rotated_codec}
\end{equation}
where $C$ denotes the combined encoding and decoding
operation. In the absence of compression,
$hQQ^\top=h$, allowing us to change the coding basis
without modifying the model architecture, weights,
or communication payload.

\paragraph{Token-adaptive energy concentration.}
Orthogonal transformations preserve total activation
energy but redistribute it across coordinates.
Since the hybrid codec protects the $K$
largest-magnitude coordinates of each token,
we define the protected energy fraction as
\begin{equation}
    \rho_K(h,Q)=
    \frac{\|\operatorname{TopK}(hQ)\|_2^2}
         {\|h\|_2^2},
    \label{eq:protected_energy}
\end{equation}
where $\operatorname{TopK}$ retains the $K$
largest-magnitude entries and zeros the remainder.
Maximizing this fraction reduces the energy exposed
to low-precision quantization at a fixed payload.

Unlike PCA, which concentrates energy within a
fixed subspace, our codec selects coordinates
independently for each token. We therefore formulate
basis learning as an orthogonal dictionary learning
problem. Given $N$ unit-normalized calibration
activations $H\in\mathbb{R}^{N\times d}$, maximizing
the mean protected energy fraction is equivalent to
\begin{equation}
    \begin{aligned}
        \min_{Q,S}\quad & \|HQ-S\|_F^2\\
        \text{subject to}\quad &
        Q^\top Q=I_d,\\
        & \|s_i\|_0\leq K,\quad i=1,\ldots,N,
    \end{aligned}
    \label{eq:dictionary_learning}
\end{equation}
where $s_i$ denotes the $i$-th row of
$S\in\mathbb{R}^{N\times d}$.
We alternate between row-wise top-$K$ thresholding
of $HQ$ and an orthogonal Procrustes update
of $Q$~\citep{schonemann1966generalized}.
We initialize with both identity and PCA bases
and retain the solution with higher mean protected
energy.

\paragraph{Prediction-aware refinement.}
Preserving activation energy does not necessarily
preserve the pretrained policy's behavior, since
the downstream model may have different sensitivities
to perturbations of similar magnitude.
We therefore refine the energy-concentrating
basis $Q_0$ by minimizing next-token prediction
discrepancy using a top-$K$ reconstruction surrogate:
\begin{equation}
    \hat h_Q=
    \operatorname{TopK}(hQ)Q^\top.
    \label{eq:topk_surrogate}
\end{equation}
Let $p_{0,u}$ and $p_{Q,u}$ denote the next-token
distributions of the original and surrogate models
at completion-token position $u$, respectively.
We minimize
\begin{equation}
    \mathcal L_{\mathrm{fit}}(Q)=
    \frac{1}{|\mathcal U|}
    \sum_{u\in\mathcal U}
    D_{\mathrm{KL}}(p_{0,u}\|p_{Q,u}),
    \label{eq:prediction_refinement}
\end{equation}
over calibration positions $\mathcal U$.
Orthogonality is maintained by parameterizing
$Q=Q_0\exp(A-A^\top)$, where
$A\in\mathbb{R}^{d\times d}$ is trainable.
Gradients flow through the retained values for
a fixed selected support. This surrogate avoids
quantizer rounding and allows the fitted basis
to be reused across remainder bit widths at
the same $K$. Appendix~\ref{app:learned_basis} compares this surrogate
with direct optimization through the hybrid codec.

\paragraph{Calibration and integration into GRPO.}
Before RL, we collect 256 calibration rollouts
from the uncompressed base model on MATH training
prompts, using 231 for fitting and 25 for checkpoint
selection based on clean-to-surrogate next-token
KL (Appendix~\ref{app:fitting}).
We learn one rotation per boundary and choice of
$K$ and keep it fixed throughout GRPO.
The same basis is used for rollout activations,
policy optimization activations, and activation
gradients, with gradient reconstruction given by
\begin{equation}
    \hat g=C(gQ)Q^\top.
    \label{eq:rotated_gradient_codec}
\end{equation}
The top-$K$ coordinates and quantization scales
are computed independently for each gradient vector.
Although the fitting objectives do not explicitly
optimize gradient compression, reusing the same
basis avoids additional calibration.

\section{Experiments and Results}
\label{sec:experiments}
\subsection{Experimental setup}
We evaluate our approach on Qwen2.5-Math-1.5B
\citep{yang2024qwen2}, partitioned into four
pipeline stages with boundaries before layers
7, 14, and 21.
We perform 300 GRPO steps on the MATH training
split~\citep{hendrycks2021measuring}, sampling
eight responses per prompt for 32 prompts per step.
To isolate the effect of the coding basis, we compare
learned, identity, and random orthogonal bases under
matched communication budgets and training
configurations, using uncompressed GRPO as a reference.
Our primary evaluation metric is MATH-500 avg@8
\citep{lightman2024let}, the mean correctness over eight responses per
problem sampled at temperature 1 (4,000 responses per seed). We remove the
boundary codec for final checkpoint evaluation. The main learning comparisons
use an FP32-scale simulator on one GPU. The timing benchmark packs
messages across four processes on one GPU under emulated links.
Appendices~A--D provide experimental details and
additional results, while Appendix~\ref{app:learned_basis}
analyzes the effects of the learned coding basis.

\subsection{Learning under communication constraints}
Learning the coding basis substantially extends the
viable compression regime of pipeline-parallel GRPO
(Table~\ref{tab:main_results}). While the learned
and identity bases perform similarly at moderate
compression ratios, their performance diverges as
the communication budget becomes more restrictive.
At $11.46\times$ compression, training with identity
and random bases largely fails to improve upon the
pretrained model, whereas the learned basis achieves
performance close to uncompressed GRPO. Across five
seeds, the learned basis trails uncompressed GRPO
by only $0.66$ percentage points. Since the compressed
configurations use identical precision allocations
and communication payloads, these results highlight
the importance of the coding basis in preserving
learning under aggressive compression.
Details on batch configurations, completed runs,
and statistical analysis are provided in
Appendix~\ref{app:extended}.

\paragraph{Why does the learned basis preserve learning?}
At $11.46\times$ compression, the learned basis produces
45 out of 96 mixed-reward groups before the first policy
update, compared with only 5 for each of the identity and
random bases and 63 for uncompressed GRPO.
Appendix~\ref{app:learned_basis} examines how the coding
basis affects activation reconstruction, next-token
prediction fidelity, and reward variation, and further
investigates the individual effects of forward and
backward compression.

\begin{table}[t]
\centering
\small
\caption{\textbf{The basis matters most at the tightest tested payload.}
MATH-500 avg@8 (\%) without the codec after 300 GRPO steps. Entries give
mean $\pm$ sample standard deviation over seeds 0--2. Uncompressed GRPO
scores $63.2\pm0.4$, and the base checkpoint scores $22.2$. Dashes denote
unavailable three-seed comparisons.}
\label{tab:main_results}
\begin{tabular}{@{}lrrrrr@{}}
\toprule
Ratio & $(K,B)$ & Bits/token & Learned & Identity & Random \\
\midrule
$3.82\times$  & $(112,3)$ & 6,432 & $63.1\pm0.6$ & $63.2\pm0.2$ & $63.3\pm0.4$ \\
$4.91\times$  & $(112,2)$ & 5,008 & $63.0\pm0.3$ & $63.4\pm0.4$ & -- \\
$6.86\times$  & $(112,1)$ & 3,584 & $63.9\pm0.3$ & $62.3\pm0.2$ & -- \\
$9.04\times$  & $(64,1)$  & 2,720 & $63.3\pm0.1$ & -- & -- \\
$11.46\times$ & $(32,1)$  & 2,144 & $62.3\pm0.4$ & $21.2\pm3.0$ & $22.1\pm2.4$ \\
\bottomrule
\end{tabular}
\end{table}

\begin{table}[!h]
\centering\footnotesize
\caption{Benchmark accuracy (\%) after 300 training steps at
11.46\(\times\) compression, averaged over matched training seeds 0--2.
The learned basis gives the highest reported compressed score in each
row, tying the random basis on greedy AIME24. Relative to uncompressed
GRPO (Clean), it scores 5.0 percentage points lower on greedy AMC23
and 4.5 lower on HumanEval, and 3.3 higher on greedy AIME24.
All checkpoints are evaluated with the codec removed.
Bold denotes the highest reported compressed score per row.}
\label{tab:benchmark-suite}
\begin{tabular}{@{}llr|rrr@{}}
\toprule
Evaluation & Benchmark & Clean & \multicolumn{3}{c}{Compressed} \\
\cmidrule(l){4-6}
& & & Learned & Identity & Random \\
\midrule
avg@8 & MATH-500 & 63.2 & \textbf{62.3} & 21.2 & 22.1 \\
\midrule
Greedy & MATH-500 & 68.4 & \textbf{67.7} & 23.3 & 26.3 \\
& Minerva-Math & 24.5 & \textbf{23.0} & 4.4 & 3.8 \\
& OlympiadBench & 34.9 & \textbf{34.0} & 16.7 & 16.9 \\
& AMC23 & 55.0 & \textbf{50.0} & 30.0 & 34.2 \\
& AIME24 & 8.9 & \textbf{12.2} & 5.6 & \textbf{12.2} \\
& AIME25 & 7.8 & \textbf{5.6} & 3.3 & 4.4 \\
& GSM8K & 75.7 & \textbf{74.6} & 14.7 & 15.1 \\
& HumanEval & 35.0 & \textbf{30.5} & 24.6 & 30.1 \\
& MBPP & 39.3 & \textbf{38.5} & 12.8 & 13.9 \\
Choice scoring & MMLU & 33.5 & \textbf{33.0} & 26.8 & 25.7 \\
avg@16 & AMC23 & 41.8 & \textbf{44.4} & 18.3 & 17.7 \\
& AIME24 & 10.1 & \textbf{8.8} & 2.8 & 2.6 \\
& AIME25 & 5.4 & \textbf{4.8} & 1.5 & 0.8 \\
\bottomrule
\end{tabular}
\end{table}

\paragraph{Additional evaluation benchmarks.}
Table~\ref{tab:benchmark-suite} reports accuracy scores with the codec
removed. OlympiadBench uses the English text-only math subset. MMLU uses
1,000 test questions and scores the highest-probability answer option.
We also sample 16 answers per AMC23 or AIME problem at temperature 1.

\subsection{Communication efficiency}

\begin{figure}[!htbp]
\centering
\includegraphics[width=\linewidth]{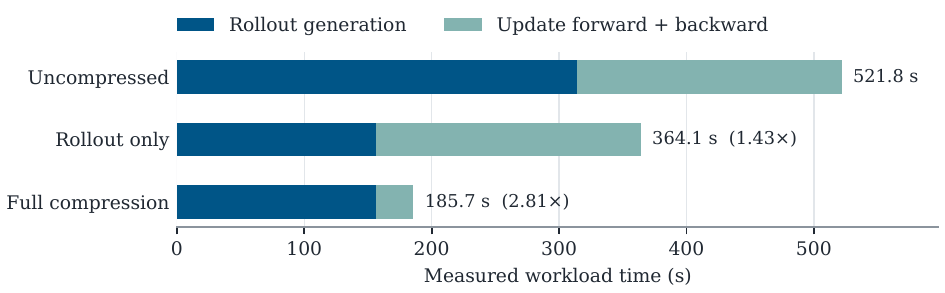}
\caption{\textbf{Compressing the update as well as rollout reduces measured workload time.}
Four processes on one L40S exchange packed messages over emulated 20 Mbit/s
links with 50 ms one-way latency. The compressed arms use \(11.46\times\)
payload compression on their coded messages. Bars show mean times over three
repeats, and speedups average within-repeat ratios. Reward scoring and
optimizer updates are outside the timed workload.}
\label{fig:runtime}
\end{figure}

To assess whether the reduction in communication
payload translates into runtime improvements, we
evaluate a packed implementation of our codec using
four pipeline processes sharing a single L40S GPU
under emulated 20 Mbit/s links with 50 ms one-way
latency. Across three repeats, we fix generation at 600 tokens per
response and use common clean-generated completions for the training
passes. The measured workload excludes reward scoring and optimizer
updates (Appendix~\ref{app:packed}).
Figure~\ref{fig:runtime} breaks down the measured workload.
At $11.46\times$ compression, compressing only
rollout communication reduces the combined generation
and forward--backward execution time from 521.8 s
to 364.1 s, yielding a $1.43\times$ speedup.
Compressing communication throughout the entire GRPO
pipeline further reduces execution time to 185.7 s,
achieving a $2.81\times$ speedup despite the
additional cost of rotations, quantization, and
message packing.
These results highlight the importance of reducing
communication during both rollout generation and
policy optimization.

In a separate 300-step training run at $11.46\times$ on one L40S,
we pack and unpack boundary activations and gradients locally throughout
GRPO. At seed 0, the packed run reaches $62.675\%$ MATH-500 avg@8 with
the codec removed, compared with $62.075\%$ for the matched FP32-scale
simulation (Appendix~\ref{app:packed}).

\section{Conclusion and Limitations}
We investigated communication-efficient pipeline-parallel
GRPO as a step toward enabling collaborative
reinforcement learning over low-bandwidth networks.
We found that hybrid compression throughout the RL
training cycle preserves learning at moderate compression
ratios, but aggressive compression can impair the
pretrained policy's ability to generate informative
training responses.
By learning orthogonal coding bases that concentrate
activation energy and preserve next-token predictions,
we extended the viable compression regime to
$11.46\times$ while retaining most of the learning
gains of uncompressed GRPO.
Our results highlight the importance of jointly
considering representation fidelity and the learning
process when designing communication compression
for RL.
The headline learning result covers one 1.5B model, one RL training task,
four stages, and 300 simulated steps. The direction ablation tests
whether to compress each path using the activation-fitted basis.
Comparing independent backward bases at a fixed backward payload remains
open. The 300-step packed run covers one seed on one GPU. End-to-end
training time over physical links remains open.

\bibliographystyle{iclr2026_conference}
\bibliography{references}

\clearpage
\appendix
\section{GRPO update and codec specification}
\label{app:codec}

\paragraph{Policy update.}
For a sampled batch, let \(\mathcal I\) contain the nonempty responses with
nonzero advantages, and let \(N=\sum_{i\in\mathcal I}|y_i|\) count their
completion tokens. For \(N>0\), we use the token-normalized loss
\begin{equation}
    \mathcal L(\theta)
    =-\frac{1}{N}\sum_{i\in\mathcal I} A_i
       \sum_{t=1}^{|y_i|}
       \log\tilde{\pi}_{\theta,\mathcal C}(y_{i,t}\mid x_i,y_{i,<t}).
    \label{eq:training-loss}
\end{equation}
We hold the sampled responses and advantages fixed and score the responses
by teacher forcing. The compressed rollout and scoring paths use the same
forward codec. Cached generation and teacher forcing can differ numerically.
The update uses the log-probability objective in
Equation~\ref{eq:training-loss} with no policy-ratio clipping, importance
weighting, or reference-policy KL penalty. If \(N=0\), we skip the optimizer step. We approximate the derivative
of the forward codec by the identity and encode the resulting activation
gradient as in Equation~\ref{eq:rotated_gradient_codec}.

\paragraph{Quantization.}
For the rotated vector \(z=hQ\), the encoder quantizes the values in \(S\)
to signed int8 by rounding \(z_i/s_{\mathrm{out}}\) and clipping to
\([-127,127]\), where \(s_{\mathrm{out}}=\max(\max_{i\in S}|z_i|,10^{-12})/127\).
For the remaining coordinates \(R\), we use
\(\sigma_R=\max(\|z_R\|_2/\sqrt d,10^{-12})\). The denominator is the original
width \(d\), corresponding to setting the protected coordinates to zero before
computing the root mean square (RMS). Let \(\Delta=c_B\sigma_R\), with
\(c_1=1.596\), \(c_2=0.9957\), and \(c_3=0.5860\) for the bit widths in
Table~\ref{tab:main_results}. For \(i\in R\), we clip
\(\lfloor z_i/\Delta\rfloor\) to
\([-2^{B-1},2^{B-1}-1]\) and add \(2^{B-1}\) to obtain an unsigned code.
The decoder subtracts this offset, adds \(1/2\), and multiplies by the step
size reconstructed from the transmitted RMS. For \(B=1\), the two
reconstruction levels are \(\pm c_1\sigma_R/2\) before scale rounding.

\paragraph{Wire layout.}
Each token uses a \texttt{uint8} record containing the int8 scale, the \(K\)
signed values, their packed indices, the remainder RMS, and the packed
remainder codes, in that order. The receiver places the high-precision
values at their transmitted indices and the remaining values in coordinate
order. The packed byte count is
\begin{equation}
    4+K+
    \left\lceil\frac{K\lceil\log_2 d\rceil}{8}\right\rceil+
    \left\lceil\frac{B(d-K)}{8}\right\rceil .
\end{equation}
For \(d=1536\), \(K=32\), and \(B=1\), the five fields occupy \(2+32+44+2+188=268\)
bytes. Packed activation scales use fp16, while packed gradient scales use
bfloat16. Both encode two bytes per scale. The 300-step simulator uses FP32
scales. A fixed 16-byte header per message records the send timestamp and
the payload length.

\section{Basis fitting and distortion analysis}
\label{app:fitting}

\paragraph{Orthogonal Procrustes update.}
For normalized calibration activations \(H\), fixing \(Q\) in
Equation~\ref{eq:dictionary_learning} gives \(S=\operatorname{TopK}(HQ)\)
row by row. With \(S\) fixed, orthogonality makes \(\|HQ\|_F^2=\|H\|_F^2\).
Minimizing the reconstruction objective is therefore equivalent to
maximizing \(\operatorname{tr}(Q^\top H^\top S)\). Write
\(H^\top S=U\Sigma V^\top\) for its singular value decomposition. We update
\(Q=UV^\top\). The PCA initialization uses eigenvectors of the uncentered
second moment of calibration activations. We run the alternating fit
from PCA and identity and select the result with higher protected energy on
the fitting split.

\paragraph{Prediction refinement and calibration.}
For each cut and choice of \(K\), we fit on 231 of 256 clean calibration
rollouts from the MATH training split and hold out 25. We optimize the
skew-matrix parameter in Equation~\ref{eq:prediction_refinement} with Adam
at a learning rate of \(2\times10^{-5}\) for 300 steps and select the
checkpoint with the lowest held-out clean-to-surrogate KL, including the
initial basis as a candidate. The other cuts remain uncompressed during
each fit. We freeze the selected matrices during GRPO.

\paragraph{One-bit remainder distortion.}
Let \(m=d-K\), and suppose the one-bit remainder reconstructs each
coordinate using its sign and a common positive magnitude \(\alpha\).
The squared error on \(R\) is
\begin{equation}
    \|z_R\|_2^2-2\alpha\|z_R\|_1+m\alpha^2.
\end{equation}
For \(\|z_R\|_2>0\), define \(s=\|z_R\|_1/(\sqrt m\|z_R\|_2)\) and
\(\beta=\alpha\sqrt m/\|z_R\|_2\). Normalizing by the full activation energy
gives \((1-\rho_K)(1+\beta^2-2\beta s)\). The first factor is the energy exposed
to low precision. The second accounts for how well a common magnitude fits
the remainder. One-bit reconstruction improves on zero-fill for this
vector when \(s>\beta/2\). The best magnitude for squared error is
\(\alpha^\star=\|z_R\|_1/m\), which gives a remainder error of
\(\|z_R\|_2^2(1-s^2)\). The deployed codec uses the RMS rule in
Appendix~\ref{app:codec}.

\paragraph{Local prediction distortion.}
For a fixed next-token prediction, let \(f(h)\) denote the logits as a function
of the boundary activation, with other inputs held fixed. Treat a perturbation
\(\delta h\) as a column vector and let \(J\) be the Jacobian of the logits.
For \(p=\operatorname{softmax}(f(h))\), the leading term of the clean-to-perturbed
KL divergence is
\begin{equation}
  \frac{1}{2}(\delta h)^\top J^\top
      \bigl(\operatorname{diag}(p)-pp^\top\bigr)J(\delta h).
\end{equation}
The downstream Jacobian and the log-sum-exp Hessian weight perturbations
by direction. Squared activation error weights all directions equally,
motivating the prediction-based objective.

\begin{figure}[htbp]
\centering
\includegraphics[width=\linewidth]{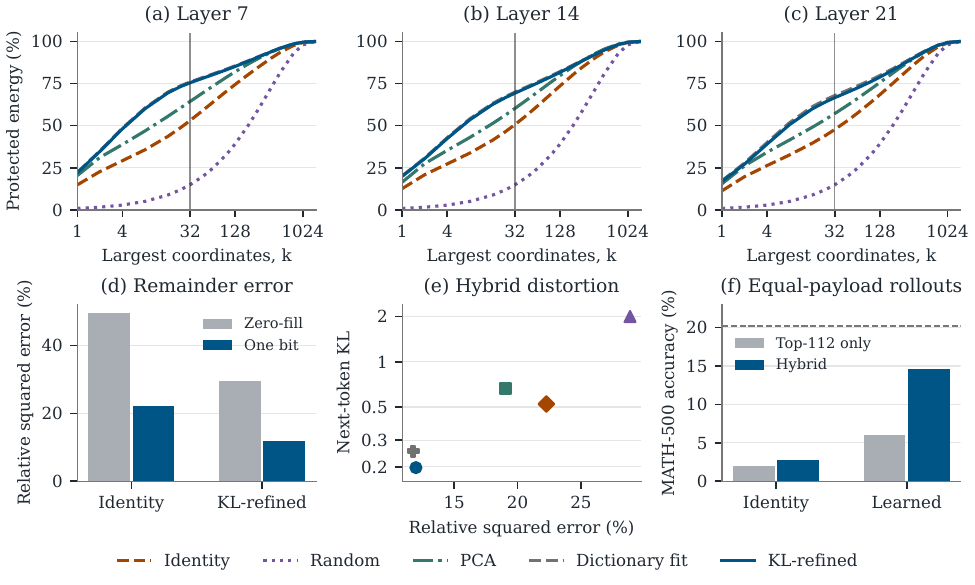}
\caption{\textbf{The learned basis concentrates energy and reduces prediction distortion.}
(a--c) Cumulative energy on shared decode activations from 128 MATH-500 prompts
with the Qwen2.5-Math-1.5B base model. Rank is logarithmic and vertical lines mark
$K=32$. (d) Mean remainder squared error relative to input energy across cuts,
using the same int8 entries for zero-fill and one-bit coding within each basis.
(e) Mean relative squared error from coding clean activations at each cut
separately versus clean-to-compressed next-token KL (log scale) on shared prefixes
with all three cuts active. (f) With all cuts active, a 2,144-bit payload, and one
response per MATH-500 problem at temperature 1, the learned hybrid and learned
top-112 codecs reach $14.6\%$ and $6.0\%$. We fit a separate rotation for each
allocation. The dashed line marks uncompressed accuracy.}
\label{fig:basis_details}
\end{figure}

\paragraph{Fitting and replay controls.}
We compare the top-\(K\) refinement with direct refinement through the hybrid
codec using the same dictionary initialization, calibration split, step budget,
and learning rate. Direct refinement uses the codec values in the forward pass
and an identity straight-through derivative through quantization. We evaluate
all fits using the deployed hybrid allocation with all three cuts active on the
base model, one response per MATH-500 prompt at temperature 1. Table~\ref{tab:fit}
reports compressed-to-clean KL on each compressed policy's own prefixes.
Figure~\ref{fig:basis_details}(e) instead measures clean-to-compressed KL
on clean prefixes. The shared-prefix replay covers 13,680 prefill vectors
and 30,341 decode vectors per cut. On prefill vectors, the learned basis retains
\(83.4\%\), \(77.4\%\), and \(71.2\%\) of the energy in the largest 32 coordinates
at the three cuts, compared with \(46.9\%\), \(44.9\%\), and \(40.2\%\) for identity.

\begin{table}[htbp]
\centering\small
\caption{Matched 11.46\(\times\) offline rollout evaluation of basis-fitting objectives.}
\label{tab:fit}
\begin{tabular}{@{}lrr@{}}
\toprule
Basis fit & MATH-500 (\%) & Rollout KL/token \\
\midrule
Dictionary learning & 7.0 & 0.1998 \\
Top-\(K\) surrogate refinement & 14.6 & 0.1797 \\
Direct hybrid refinement & 12.6 & 0.1879 \\
\bottomrule
\end{tabular}
\end{table}

\section{Extended training results and ablations}
\label{app:extended}

\paragraph{Training and evaluation protocol.}
We use the \texttt{train} splits of all seven subject configurations of
\texttt{EleutherAI/hendrycks\_math}. The loader keeps prompts with an
extractable boxed reference answer. We generate eight responses per prompt
at temperature 1 with a 1,024-token cap. A correct final answer earns
reward one, using symbolic answer verification. We update the model with
AdamW~\citep{loshchilov2018decoupled} at a learning rate of \(10^{-6}\), zero
weight decay, and gradient norm clipping at 1.0, using FP32 master weights
and bfloat16 autocast. Clean GRPO and the 3.82\(\times\) compressed arms fix the
generation batch size at 64 and the training microbatch size at 1. The
6.86\(\times\) and higher-rate compressed runs choose these sizes by GPU
memory. Every 50 steps we measure greedy and single-sample
MATH-500, including runs through the codec for the compressed arms.
Final avg@8 uses the \texttt{test} split of \texttt{HuggingFaceH4/MATH-500}
and evaluates with the codec removed.

\begin{figure}[htbp]
\centering
\includegraphics[width=0.95\linewidth]{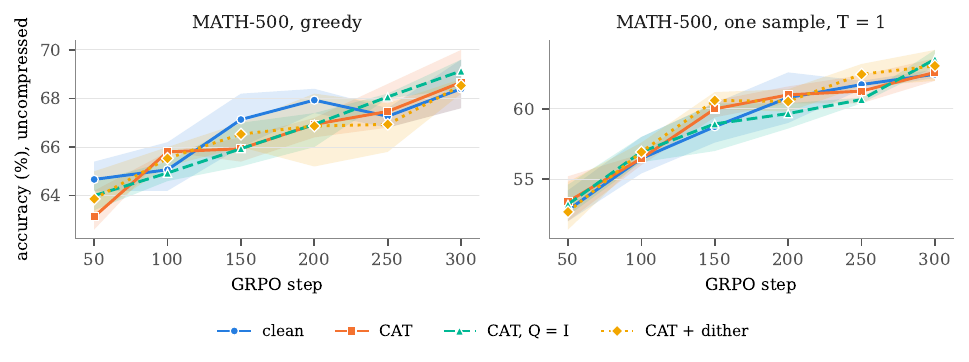}
\caption{Uncompressed checkpoint evaluation on MATH-500 during
3.82\(\times\) training. Panels show greedy decoding and one response per
problem sampled at temperature 1. Lines give three-seed means and bands
span the minimum and maximum seed scores. Step 0 is omitted
(\(25.4\%\) greedy, \(21.0\%\) sampled).}
\label{fig:moderate-curves}
\end{figure}

\paragraph{Uncertainty and training curves.}
We report sample standard deviations across training seeds in
Table~\ref{tab:main_results}. For the learned-minus-clean difference at
11.46\(\times\), we average the correctness of eight responses within each
problem. We draw 4,000 hierarchical bootstrap replicates, independently
resampling the training seeds within each arm and resampling the same set
of 500 problems across arms in each replicate. The percentile interval is
\([-1.90,+0.20]\) points over seeds 0--2 and \([-1.55,+0.30]\) over seeds
0--4. Figure~\ref{fig:training_signal} shows trajectories for seeds 0--2
at 11.46\(\times\). Figure~\ref{fig:moderate-curves} shows the trajectory at
3.82\(\times\), where both compressed bases improve over training.

\paragraph{Moderate-rate and smaller-model ablations.}
At 3.82\(\times\), full compression and rollout-only compression yield
\(63.1\%\) and \(63.2\%\) final MATH-500 avg@8, respectively. The rollout-only
arm leaves the update forward and backward paths uncompressed and uses no
importance weighting. For learned full compression, the uncompressed
checkpoint's avg@8 differs from clean GRPO by \(-0.07\) percentage points
(95\% bootstrap interval \([-1.22,+1.03]\)). With subtractive dither, the
same 1.5B setting yields \(62.9\%\). Dither adds noise within one quantization
step before rounding and subtracts the same noise during reconstruction.
Finite-range clipping can introduce bias.

For Qwen2.5-0.5B-Instruct at 3.9\(\times\), full compression reaches \(32.4\%\)
avg@8 compared with \(32.0\%\) for clean GRPO, with three seeds per arm.
Greedy evaluation gives \(31.8\%\) for compressed training across two seeds
and \(35.7\%\) for clean training across three. We selected avg@8 as the
primary metric after observing this greedy gap. The 0.5B dither runs reach
\(24.2\%\) avg@8 after 300 steps across three seeds, with degradation emerging
after step 200.

\section{Packed execution and numerical agreement}
\label{app:packed}

\paragraph{Timing protocol.}
Four pipeline processes share one L40S under receiver-side emulation of
symmetric, lossless 20 Mbit/s links with 50 ms one-way latency. Each arm
generates eight completions of 600 tokens for each of 32 MATH prompts.
The forward and backward passes reuse the same clean-generated completions
for 18 prompt groups (144 sequences) to approximate the number of retained
groups in an update. We use synthetic advantages. Timing includes generation,
forward and backward computation, packing, and transport. Reward computation
and optimizer updates are outside the timed workload. Table~\ref{tab:timing}
averages three repeats per rate, pairing each compressed measurement with
its own uncompressed control. Generation retains a latency cost because
later decode steps consume tokens returned from the last stage.

\begin{table}[htbp]
\centering\small
\caption{Wall time (s) and payload (MB per boundary) under link emulation.
Speedup averages the within-repeat ratios. Boundary payload excludes
transport headers and token IDs returned to the first stage.}
\label{tab:timing}
\begin{tabular}{@{}llrrrrr@{}}
\toprule
Ratio & Configuration & Generation & Fwd.+bwd. & Total & Speedup & MB/cut \\
\midrule
$3.82\times$ & Clean & 314.7 & 207.3 & 522.0 & $1.00\times$ & 1315.9 \\
& Rollout only & 186.8 & 207.3 & 394.2 & $1.32\times$ & 809.0 \\
& Full compression & 186.8 & 62.8 & 249.6 & $2.09\times$ & 344.4 \\
$11.46\times$ & Clean & 314.3 & 207.5 & 521.8 & $1.00\times$ & 1315.9 \\
& Rollout only & 156.6 & 207.5 & 364.1 & $1.43\times$ & 689.2 \\
& Full compression & 156.6 & 29.1 & 185.7 & $2.81\times$ & 114.8 \\
\bottomrule
\end{tabular}
\end{table}

\paragraph{Numerical agreement.}
On a random four-layer Qwen2 at width 64 with \(K=8\) and a two-bit
remainder, the aggregate relative parameter-gradient errors against the
FP32-scale simulator are \(0.1\%\) with two stages and \(1.1\%\) with three
stages. At the headline width of 1,536 with four stages, \(K=32\), and a
one-bit remainder, we compare on the same six synthetic sequences and
microbatches. Aggregate relative gradient error is the norm of the
concatenated parameter-gradient difference divided by the reference
gradient norm. It is below \(10^{-6}\) against a single-process reference
using the same rounded scales and \(37.2\%\) against the FP32-scale
simulator. The largest individual-tensor relative discrepancy against FP32
scales is \(69.6\%\).

\paragraph{Packed training.}
We repeat the first 50 steps of the 11.46\(\times\) learned-basis run at seed 0
on one L40S, using the same rotations and MATH reward. The packed variant
encodes and decodes messages during rollout and both passes of the update.
Table~\ref{tab:packed-pilot} shows the checkpoint scores. Across steps
41--50, mean rollout reward is \(24.0\%\) with packing and \(23.6\%\) with
FP32 scales. We continue the packed run to step 300 and evaluate its final
checkpoint with the codec removed, sampling eight responses per MATH-500
problem at temperature 1. The packed run reaches $62.675\%$ avg@8,
compared with $62.075\%$ for the FP32-scale run at the same seed.

\begin{table}[htbp]
\centering\small
\caption{Step-50 MATH-500 accuracy (\%) at 11.46\(\times\) for seed 0.
Every cell uses all 500 problems. Sampled evaluation uses one response per
problem at temperature 1.}
\label{tab:packed-pilot}
\begin{tabular}{@{}lrr@{}}
\toprule
Evaluation & Packed & FP32-scale simulator \\
\midrule
Uncompressed, greedy & 61.8 & 62.4 \\
Uncompressed, sampled & 49.0 & 46.0 \\
Through the codec, greedy & 47.8 & 46.4 \\
Through the codec, sampled & 25.0 & 23.0 \\
\bottomrule
\end{tabular}
\end{table}

\section{Understanding the learned basis}
\label{app:learned_basis}
\begin{figure}[!htbp]
\centering
\includegraphics[width=\linewidth]{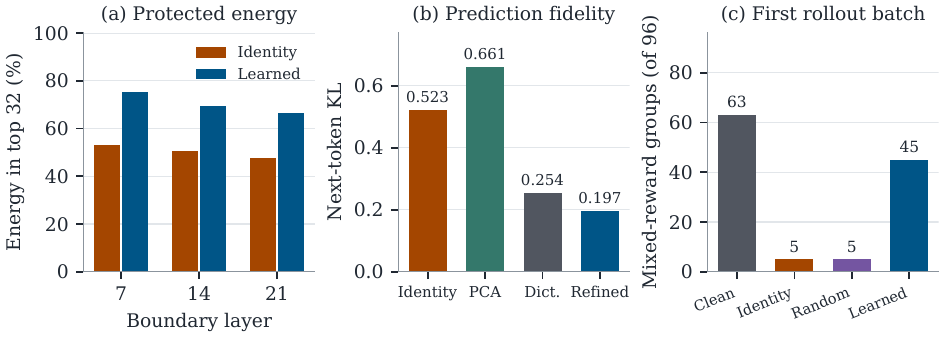}
\caption{\textbf{Learned bases protect more activation energy and preserve more mixed-reward groups.}
(a) Fraction of decode activation energy in the 32 coordinates coded at int8,
at each cut. (b) Clean-to-compressed next-token KL for four hybrid-codec bases,
measured on shared clean prefixes with all cuts active. Dict. denotes the
dictionary-learning initialization. Panels (a) and (b) use
128 MATH-500 prompts on the base model. (c) Mixed-reward groups in the first
training batch before any update, summed across seeds 0--2. Each seed contributes
32 prompts with eight sampled responses each. Compressed arms use \(11.46\times\).}
\label{fig:basis_analysis}
\end{figure}

To understand the effectiveness of learned coding
bases, we examine activation reconstruction and
prediction fidelity at $11.46\times$. We replay clean completions from
128 MATH-500 prompts on the base model, with one sample per prompt at
temperature 1 and a 256-token cap. We measure squared reconstruction error
relative to input energy on clean decode activations coded separately at
each cut. On the same prefixes, we measure clean-to-compressed next-token
Kullback--Leibler (KL) divergence with all three cuts active.
As shown in Figure~\ref{fig:basis_analysis}, the
learned basis increases the mean fraction of
activation energy captured by the 32 high-precision
coordinates from $50.4\%$ to $70.5\%$ across the
three pipeline boundaries, reducing the relative
squared reconstruction error of the one-bit
remainder from $22.3\%$ to $12.0\%$.
However, improved reconstruction does not necessarily
translate into improved predictions:
PCA reduces the relative squared reconstruction
error from $22.27\%$ to $19.03\%$ compared with
the original basis, while increasing next-token
KL from $0.523$ to $0.661$.
Conversely, prediction-aware refinement of the
dictionary-learned basis reduces next-token KL
from $0.254$ to $0.197$ as reconstruction error increases from
$11.75\%$ to $11.98\%$.
These observations support our two-stage
basis-learning procedure: energy concentration
reduces the energy exposed to aggressive quantization,
while prediction-aware refinement accounts for the
downstream model's sensitivity to compression-induced
perturbations.

\begin{figure}[t]
\centering
\includegraphics[width=\linewidth]{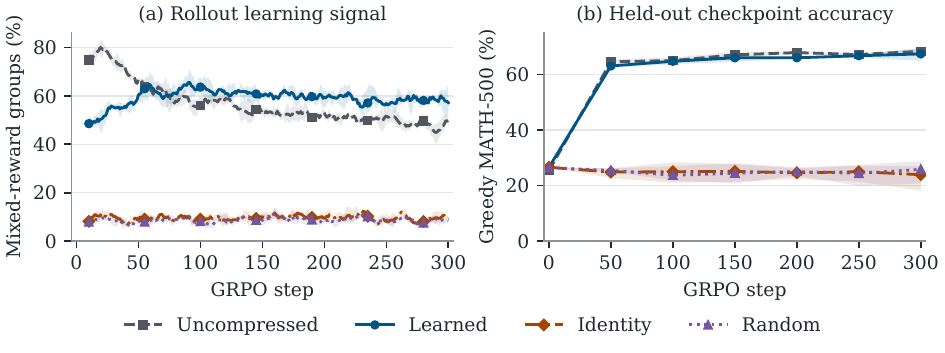}
\caption{\textbf{Learned coding bases preserve learning dynamics at \(11.46\times\).}
(a) Fraction of rollout groups with both reward outcomes, shown as a trailing
10-step mean. Each step has 32 groups of eight responses. (b) Greedy MATH-500
accuracy with the codec removed, evaluated every 50 steps from initialization
to step 300. Lines give means across seeds 0--2 and bands span the minimum
and maximum across seeds.}
\label{fig:training_signal}
\end{figure}

To investigate whether improved prediction fidelity
translates into a more informative learning signal,
we measure the fraction of rollout groups containing
both correct and incorrect responses.
Before the first policy update, at $11.46\times$
compression, the learned basis produces 45 out of
96 mixed-reward groups across three seeds, compared
with only 5 for each of the identity and random
bases and 63 for uncompressed GRPO.
The compressed arms start from identical model weights and share
the same payload and quantizer. Since no update has occurred, their
first-batch difference isolates an effect of the forward coding basis
on reward variation. The learned basis continues to produce more
mixed-reward groups than identity and random bases during training
(Figure~\ref{fig:training_signal}).

\paragraph{Forward and backward compression.}
We train two additional learned-basis arms for 300 steps on seeds 0--2.
The activation-only arm compresses the rollout and scoring activations
with the same codec and transmits uncompressed gradients. The
gradient-only arm keeps both forward paths uncompressed and compresses
activation gradients. Each compressed direction uses the same learned
rotations and 2,144-bit payload as full compression. The activation-only
arm reproduces the full-compression first-batch count of 45 of 96
mixed-reward groups. With the codec removed for final evaluation,
MATH-500 avg@8 is \(62.73\%\) for activation-only, \(62.00\%\)
for gradient-only, \(62.29\%\) for full compression, and \(63.17\%\)
for uncompressed GRPO. These results show that each learned-basis
configuration retains most of the training gain at this payload.

We further investigate how precision allocation
and basis refinement affect the fidelity of the
compressed policy.
At an identical payload of 2,144 bits per token,
the learned hybrid codec with 32 \texttt{int8}
coordinates and a one-bit remainder achieves
$14.6\%$ sampled MATH-500 accuracy, compared
with $6.0\%$ when transmitting 112 \texttt{int8}
coordinates and discarding the remainder, with
a separate basis fitted for each allocation. Both settings compress all
three cuts of the base model and sample one response at temperature~1
for each of the 500 problems.
This suggests that retaining a low-precision
approximation of the remaining coordinates is
more effective than allocating the entire budget
to high-precision coordinates in this setting.
We also compare prediction-aware refinement
through the top-$K$ surrogate with direct
refinement through the hybrid codec using a
straight-through estimator.
When evaluated with the same hybrid codec, the
surrogate-fitted basis achieves higher sampled
accuracy ($14.6\%$ versus $12.6\%$) and lower
per-token rollout KL ($0.1797$ versus $0.1879$). This comparison measures
compressed-to-clean KL on each compressed policy's own sampled prefixes.
These results support our choice of hybrid
precision allocation and surrogate-based
refinement at the tested communication budget.

\end{document}